\documentclass{article}

\PassOptionsToPackage{table}{xcolor}

 \usepackage[eandd, final]{neurips_2026}

\usepackage[utf8]{inputenc} 
\usepackage[T1]{fontenc}    
\usepackage{hyperref}       
\usepackage{url}            
\usepackage{booktabs}       
\renewcommand{\arraystretch}{1.2} 
\usepackage{multirow}
\usepackage{subcaption}
\usepackage{color, colortbl, xcolor}
\definecolor{Gray}{gray}{0.9}
\definecolor{light-gray}{gray}{0.95}
\usepackage{amsfonts}       
\usepackage{nicefrac}       
\usepackage{microtype}      
\usepackage{xcolor}         
\usepackage{graphicx}       
\usepackage[most]{tcolorbox}
\hypersetup{hidelinks}
\usepackage{duckuments} 

\usepackage{amsmath,amsfonts,bm}

\def\eqref#1{equation~\ref{#1}}

\def\1{\bm{1}}

\DeclareMathAlphabet{\mathsfit}{\encodingdefault}{\sfdefault}{m}{sl}
\SetMathAlphabet{\mathsfit}{bold}{\encodingdefault}{\sfdefault}{bx}{n}

\usepackage{booktabs}    
\usepackage{multirow}    
\usepackage{array}       
\usepackage[table]{xcolor} 

\usepackage{pgfplots}
\pgfplotsset{compat=1.18}
\usepgfplotslibrary{groupplots}
\usepackage{booktabs, multirow, adjustbox, colortbl, array}
\usepackage{pdflscape}
\usepackage{hyperref}
\usepackage{tcolorbox}
\usepackage{rotating}
\usepackage{subcaption} 
\usepackage{graphicx}
\usepackage{booktabs}
\usepackage{caption}
\usepackage{booktabs}
\usepackage{tabularx}

\usepackage{pgf} 
\newcommand{\vsrand}[3]{%
  \pgfmathsetmacro{\d}{#1-#2}%
  \pgfmathsetmacro{\ad}{abs(\d)}%
  \ifdim \ad pt < #3pt \textsuperscript{\scriptsize$\circ$}%
  \else%
    \ifdim \d pt > 0pt \textsuperscript{\scriptsize$\blacktriangle$}%
    \else \textsuperscript{\scriptsize$\blacktriangledown$}%
    \fi%
  \fi%
}

\definecolor{subrandom}{gray}{0.65} 

\definecolor{bestgreen}{HTML}{aaf1aa}
\definecolor{secondgreen}{HTML}{ddf5dd}
\definecolor{bestblue}{HTML}{A8C8E8}
\definecolor{secondblue}{HTML}{E3EDFB}
\definecolor{worstred}{HTML}{F5D5D5}

\usepackage{placeins}
\usepackage{capt-of}

\title{Acting Without Knowing: Multimodal Models Do Not Yet Understand the Consequences of Their Actions}

\author{
  {\normalsize
  \textbf{Eunice Yiu}$^{1}$ \;
  \textbf{Shiry Ginosar}$^{2}$ \;
  \textbf{Alison Gopnik}$^{1}$ \;
  \textbf{Kevin Murphy}$^{3}$ \;
  \textbf{Kelsey Allen}$^{4}$
  } \\[0.7em]
  {\small
  $^{1}$University of California, Berkeley \quad
  $^{2}$Toyota Technological Institute at Chicago
  } \\
  {\small
  $^{3}$Google DeepMind \quad
  $^{4}$University of British Columbia
  } \\[0.4em]
  {\scriptsize
  \texttt{\{ey242,gopnik\}@berkeley.edu} \;
  \texttt{shiry@ttic.edu} \;
  \texttt{murphyk@gmail.com} \;
  \texttt{krallen@cs.ubc.ca}
  }
}

\begin{document}

\maketitle

\begin{abstract}
Evaluations of large multimodal models (LMMs) often conflate behavioral task success with true physical understanding. However, classical accounts of ``world models'' motivate evaluating three interconnected capacities: planning, prediction, and transfer to novel actions. Because current benchmarks typically test these three abilities in isolation, they can obscure how these capacities relate
within the same models and tasks. In this paper, we propose a joint evaluation protocol to test whether LMMs acquire a more complete and consistent understanding of the physical world. Using a suite of virtual physics-based puzzles, models are tasked with placing a tool in a scene to alter its dynamics, iteratively revising their placements based on visual feedback. By testing the same models on the exact same tasks, we uncover an uneven correspondence between acting and knowing. While LMMs can sometimes solve diverse physical goals under an interactive action-feedback protocol, their successful actions are often accompanied by inaccurate predictions of their consequences. Models show weak and inconsistent prediction of the consequences of their own proposed actions, and their predictive transfer to new actions is partial and inconsistent compared to humans. Ultimately, we show that even when models act successfully, the correspondence among planning, prediction, and transfer remains uneven and model-dependent. We therefore argue that benchmarks for LMMs should not measure task success alone, but should jointly evaluate planning, prediction, and transfer.
\end{abstract}
\section{Introduction}

\noindent
``If the organism carries a ‘small-scale model’ of external reality...it is able to try out various alternatives, conclude which is the best of them, react to future situations before they arise, utilize the knowledge of past events in dealing with the present and future.''
\vspace{-1.5em}

\null\hfill ---Kenneth Craik, \emph{The Nature of Explanation}

A system possessing a true internal model of its environment should be able to do more than recognize a scene or choose a plausible action. It should be able to use its internal model in three connected ways. First, it should \textbf{plan} and replan: propose an action, observe what happens, and improve its next attempt. Second, it should \textbf{predict}: anticipate the consequences of its own actions before seeing them unfold. Third, it should exhibit \textbf{transfer to new actions}: use what it has learned from past actions to reason about the consequences of novel actions. This follows Craik's idea of a ``small-scale model'': these abilities are not isolated, but rather the joint products of a single, unified representation~\cite{craik1967nature}. In modern AI, this concept has resurfaced under the banner of ``world models,'' which are valuable precisely because they are expected to support acting, forecasting, and generalizing from a common internal representation~\citep{ha2018world,hafner2019learning}.

\begin{figure*}[t]
    \centering
    \includegraphics[ width=\linewidth,trim={0 2mm 0 0},clip]{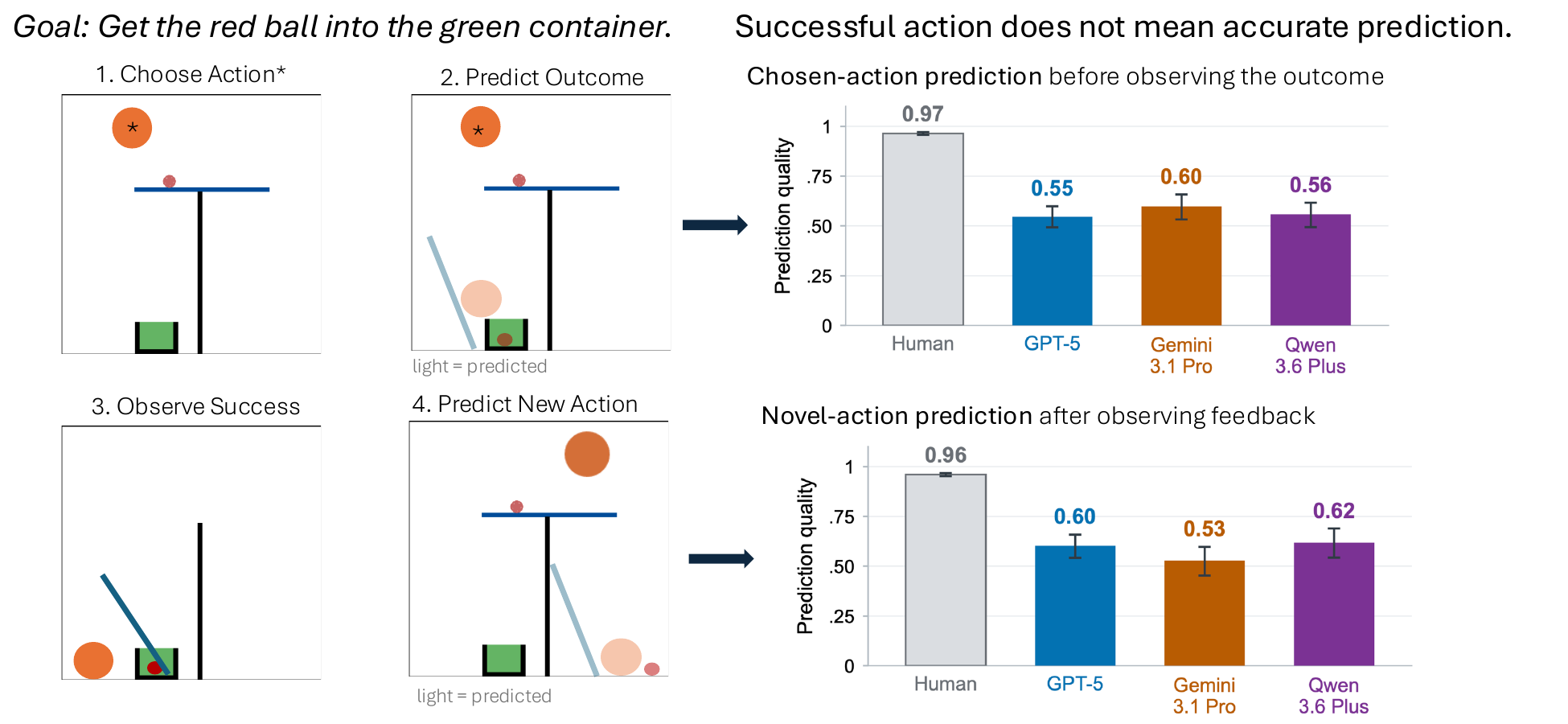}
    \caption{
        \textbf{Successful action does not guarantee accurate prediction.}
        Left: Our evaluation tests whether agents can predict the
        consequences of chosen actions before feedback and the outcomes
        of novel actions after interaction.
        Right: On tasks solved by all agents, LMMs exhibit substantially
        lower prediction quality than humans for both chosen and novel
        actions.
        Action success is fixed at 1 by selection.
        Prediction quality (PQ; 0--1) measures graded endpoint similarity
        ($\sigma=150$ pixels, with exit-state scoring).
        Error bars show uncertainty intervals.
        }
    \label{fig:teaser}
    \vspace{-1.8em}
\end{figure*}

This gives rise to a simple but demanding test for frontier multimodal models. It is not enough to ask whether a model can solve a physical task, or whether it can answer a question about what will happen next, or whether it improves on a related problem. A world model account predicts that these capacities \textbf{should hang together}. A model that truly understands the relevant physical structure should be able to use that structure to choose better actions, predict their consequences, and carry useful strategies across related tasks. Yet existing evaluations typically measure only one piece at a time. Prediction benchmarks ask whether models can say what will happen, but not whether they can use that knowledge to act. Goal-completion benchmarks ask whether models can eventually solve a task, but not whether success is accompanied by accurate prediction or reusable strategy. Transfer benchmarks ask whether prior experience helps, but often do not test whether the same model can also predict and plan on the original tasks~\citep{bakhtin2019phyre,chow2025physbench,krojer2025shortcut,riochet2018intphys}. As a result, strong performance on any single benchmark can overstate what has been learned: a model may have one part of the world-model package without the others.

We test these capacities together in an interactive virtual tool-use environment adapted from cognitive science~\citep{allen2020rapid}. In each puzzle, a model must place a tool into a physical scene to achieve a goal. After each attempt, it observes the resulting rollout and can revise its next action. This setting lets us evaluate planning, prediction, and transfer to new actions on the \emph{same} puzzles and the \emph{same} models, rather than comparing separate scores across unrelated benchmarks. It also provides dense ground truth over possible actions, allowing us to ask not only whether models succeed, but how they search, what they can predict about their own actions, and when prior experience helps.

We organize the evaluation around three questions. First, can models \textbf{plan and replan from feedback}? We measure whether they improve over repeated attempts, whether they solve diverse physical goals, and whether improvement reflects action selection beyond uniform random search. Second, can models \textbf{predict the consequences of their own actions}? Before observing a rollout, we ask whether models can anticipate the spatial consequences of their chosen actions, particularly where objects will end up. We then test whether prediction quality is linked to action success on the same puzzles. Third, can models \textbf{transfer what they have learned to new actions}? After interacting with a puzzle, we test whether models can better predict the outcomes of novel, untried tool placements in the same environment. This asks whether experience supports action-level generalization: not merely repeating previously attempted actions, but using past rollouts to reason about the consequences of new actions. 

Across these evaluations, we find uneven correspondence within models (Figure~\ref{fig:teaser}). Models solve a nontrivial fraction of physical goals and benefit from feedback, yet their successful actions are often accompanied by inaccurate predictions. Although successful actions are modestly better predicted than failed actions, the relationships involving novel actions are less consistent after accounting for shared task difficulty and feedback exposure. On tasks successfully solved by all agents, humans exhibit substantially higher prediction quality, providing a useful behavioral reference.

The contribution of this paper is both methodological and empirical. Rather than treating planning, prediction, and transfer to new actions as independent checkboxes for physical competence, we introduce a \textit{joint evaluation} to assess how
these capacities correspond within the same models and tasks. Under this unified lens, current LMMs do not yet exhibit the behavioral signature of a cohesive internal model. We do not claim that frontier models possess \textit{zero} physical understanding, nor do we seek to define an absolute threshold for ``having'' a world model. Rather, we demonstrate that successful action provides only partial evidence of predictive competence, motivating joint evaluation of these capacities. This is a phenomenon that any theory claiming LMMs possess unified world models must reconcile.

\section{Related Work}

\paragraph{Physical reasoning benchmarks.}
Recent benchmarks reveal limitations in LMM physical reasoning,
particularly planning and prediction
~\citep{bordes2025intphys,chow2025physbench,krojer2025shortcut,
luo2026vision,motamed2025generative,riochet2018intphys}.
Many assess static, zero-shot judgments rather than
feedback-guided action, despite the importance of
perception-action experience in physical reasoning
~\citep{adolph2019motor,gibson2014ecological,held1963movement}.
Building on interactive environments such as Virtual Tools,
Phyre, Phy-Q, and AIBirds
~\citep{allen2020rapid,bakhtin2019phyre,xue2023phy,renz2015aibirds},
we test whether pretrained LMMs can act, predict action
consequences, and transfer experience within the same environment.
Unlike simulator-supervised approaches focused on generated QA
or structured-state tasks
~\citep{prabhudesai2026solving,matthews2024kinetix},
our evaluation jointly measures these capacities through
visual interaction.

\paragraph{Video and temporal reasoning.}
Video benchmarks test whether multimodal models integrate information across frames, track certain objects and events, and answer questions about observed sequences~\citep{fu2025video,li2025videochat,li2024mvbench,mangalam2023egoschema,patraucean2023perception}. In our setting, temporal evidence is embedded within interaction: rollout frames are feedback for choosing future actions, not just inputs for retrospective video understanding. This lets us ask whether models that use past frames to act can also predict unseen consequences.

\paragraph{World models and acting--knowing dissociations.}
World-model accounts posit internal representations that jointly support prediction, planning, and generalization~\citep{craik1967nature,tolman1948cognitive,sutton1991dyna}. This view motivates latent dynamics models~\citep{hafner2019learning,hansen2023td,schrittwieser2020mastering}, semantic world models over object states and relations~\citep{berg2025semantic}, and accounts in which world models support transfer~\citep{anand2021procedural,ha2018world,hafner2025mastering,radford2021learning}. The expectation is that action success, prediction, and transfer should co-occur. At the same time, recent work cautions that behavioral success on one probe can mask incoherent or non-transferable competence~\citep{vafa2024evaluating,mancoridis2025potemkin}. We extend this dissociation test to interactive visual physics, where all three capacities are measured within the same models and tasks against simulator ground truth.

\section{Experiments}\label{sec:methods}

\begin{figure}[t]
    \vspace{-1em}
    \centering
    \includegraphics[width=\linewidth]{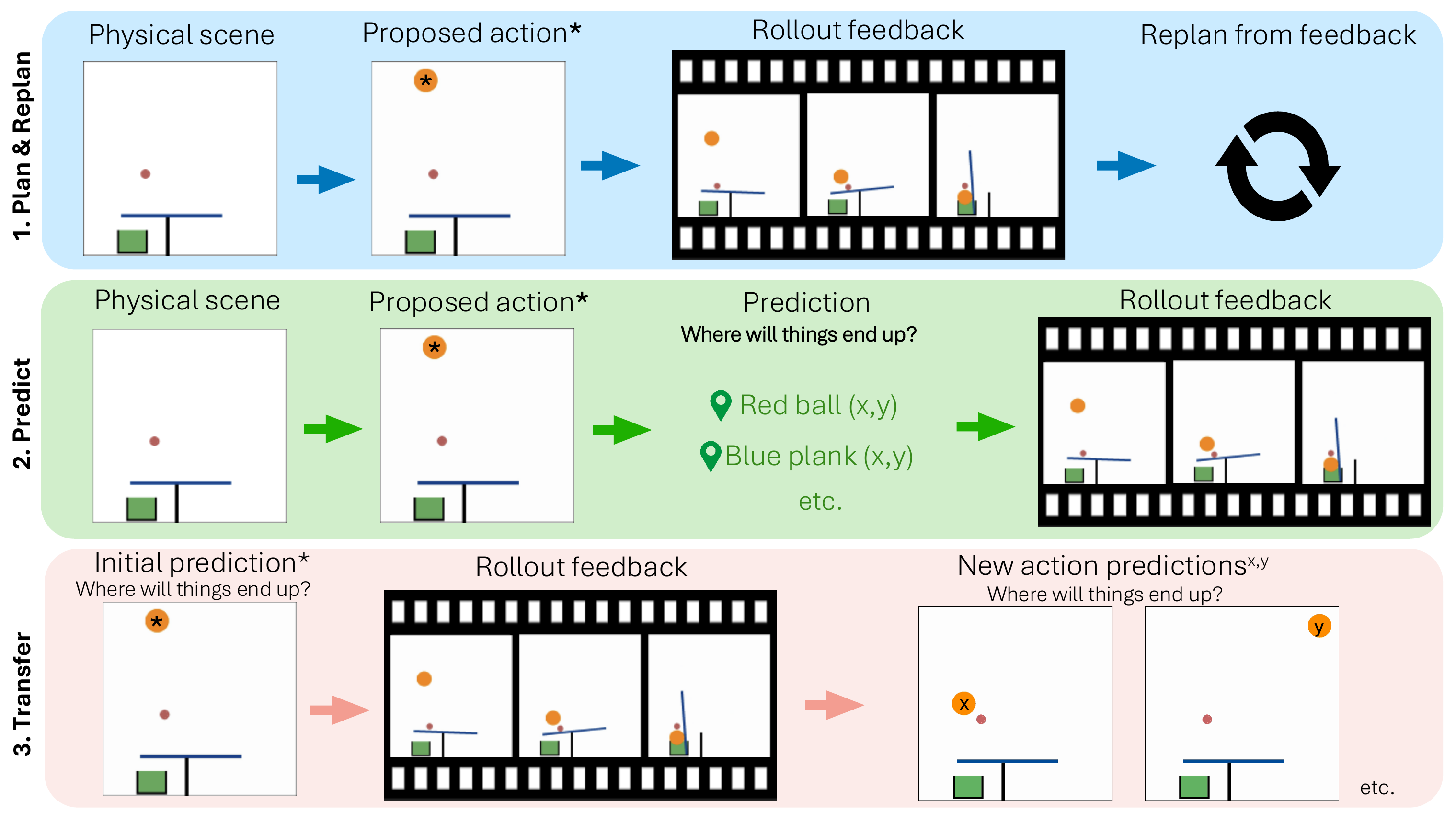}
    \vspace{-1.5em}
    \caption{\textbf{Action-centered evaluation of planning, prediction, and transfer.}
    A Craik-style world model should allow an agent to try actions (tool placement with asterisk), anticipate their consequences, and use experience to reason about new actions. \textbf{1. Plan \& Replan} tracks goal success over repeated attempts. \textbf{2. Predict} tests action-level prediction by asking whether better actions are accompanied by more accurate predictions of their outcomes. \textbf{3. Transfer} tests predictive transfer to new actions by asking whether interaction with a puzzle improves predictions for new, untried counterfactual actions in the same environment.}
    \label{fig:expt}
\end{figure}

\paragraph{Joint evaluation protocol.} We jointly evaluate three action-centered capacities within the same virtual physics environments (Figure~\ref{fig:expt}). ``Action-centered'' means that a model's proposed placement anchors both its goal outcome and its prospective prediction. We assess \textbf{planning and replanning} through success over repeated attempts; \textbf{action-level prediction} through forecasts made before the chosen action is executed; and \textbf{transfer to new actions} through predictions for untried placements in the same environment. We then test correspondence among these capacities within models and tasks.

\paragraph{Environment and Tasks.}
We adapt the Virtual Tools paradigm of Allen et al.~(2020), a controlled setting for feedback-guided physical problem solving. Our benchmark contains 1,692 generated goals across five categories---contact, containment, movement, orientation, and position (Table~\ref{tab:goals}) in 132 unique environment configurations. The environment configurations comprise 66 visual layouts under two tool directions. The main model comparisons use 1,651 completed, prediction-reconciled model episodes (40 episodes did not reach completion for Qwen 3.6 Plus despite increasing output allowance to 32,768 tokens; these episodes were excluded from the main model analyses). Tasks involve placing a tool in a 2D physical scene to achieve a specified goal. After each placement, a Pygame-based physics simulator executes the rollout, renders visual feedback, and resets the scene for the next attempt. Models receive the initial scene,
information about movable and fixed objects, tool geometry, and visual rollout feedback, but not simulator parameters such as mass, friction, density, or exact object states. 

Instead of just reusing the original Virtual Tools benchmark tasks,
we programmatically generate new goals and predictions by
exhaustively simulating valid tool placements and extracting
physical events, including contact, movement, and orientation.
These simulator-generated event graphs define novel goal
specifications and prediction questions, reducing reliance
on memorized benchmark solutions.
To estimate task difficulty, we compute a random-search
baseline for each goal. Let $p_g$ denote the fraction of
valid placements that solve goal $g$. Under uninformed
random search, the probability of success within $k$
attempts is $1-(1-p_g)^k$. We exclude overly easy goals that have a 50\% probability of success within two random attempts. We additionally use this quantity to estimate an eight-attempt uniform random-search baseline
(Section~4.1).

\paragraph{Model Details.}
We evaluate three large multimodal models: GPT-5 (\texttt{gpt-5-2025-08-07}), Gemini 3.1 Pro (\texttt{gemini-3.1-pro-preview}), and Qwen3.6-Plus (\texttt{qwen3.6-plus}). The reported model comparisons use experiment seed 2026, with up to eight valid action attempts per task; they are not averages over three experimental seeds. No model weights are updated during interaction. On subsequent attempts the initial scene, previous textual actions and predictions, and any revealed success/failure labels remain in context; only the latest 32-frame rollout is retained. The complete prompt history and a worked example are provided in Appendix~\ref{app:model_prompts}. 

All models receive the same visual inputs, prompts,
output format, and interaction protocol. Each rollout is presented as 32 uniformly sampled frames spanning the full simulation, together with its duration at 60 FPS. We use 32 frames because rollouts typically
last no more than 10 seconds, while larger frame sequences caused provider-dependent runtime failures. For each attempted placement, models return a proposed tool location together with prospective predictions of object endpoints, before seeing that action's rollout. We use temperature 0.2 for Gemini 3.1 Pro and Qwen3.6-Plus;
a 156-goal pilot found no significant performance differences
at temperatures 0 and 1 (Appendix~\ref{app:temperature_sensitivity}). GPT-5 is evaluated with medium reasoning effort.

\paragraph{Compute resources.}
We evaluated GPT-5, Gemini, and Qwen3.6-Plus through
the OpenAI, Google Gemini, and Alibaba Cloud APIs,
respectively. Simulation, task generation, scoring,
and figure generation ran locally on CPU.
All task configurations, prompts, and model outputs are
publicly available at 
\url{https://github.com/vp-2026/virtual_physics}.

\begin{table*}[t]
\centering
\scriptsize
\setlength{\tabcolsep}{2.5pt}
\renewcommand{\arraystretch}{1}
\begin{tabularx}{\textwidth}{
  p{0.12\textwidth}
  p{0.28\textwidth}
  p{0.56\textwidth}
}
\toprule
\textbf{Goal category} &
\textbf{Goal types} &
\textbf{Goal type examples} \\
\midrule
Contact &
Final contact; loss of contact; transient contact; multi-object contact &
\textit{Loss of contact:} Get the red ball to stop touching the blue plank.
\newline
\textit{Transient contact:} Get the blue plank to touch the red ball during rollout, then separate by the final frame. \\
\addlinespace[0.4em]
Position &
Relative final position; support relations; floor, ceiling, and wall relations &
\textit{Relative position:} Get the blue plank to end left of the red ball.
\newline
\textit{Support relation:} Get the red ball to rest on top of the blue plank. \\
\addlinespace[0.4em]
Movement &
Single-object displacement; coordinated movement between objects &
\textit{Single-object movement:} Get the red ball to move upward during rollout.
\newline
\textit{Joint movement:} Get the blue plank and red ball to move upward together. \\
\addlinespace[0.4em]
Containment &
Final containment; partial containment; transient container entry or exit &
\textit{Final containment:} Get the red ball to end inside the green container.
\newline
\textit{Transient entry:} Get the red ball to enter the green container during rollout, but not remain inside at the final frame. \\
\addlinespace[0.4em]
Orientation &
Rollout rotation; final orientation change &
\textit{Rollout rotation:} Get the blue plank to rotate clockwise.
\newline
\textit{Final orientation:} Get the blue plank to end roughly horizontal. \\
\bottomrule
\end{tabularx}
\vspace{-0.5em}
\caption{
\textbf{Physics goal categories examined in our experiments}.}
\label{tab:goals}
\vspace{-1.5em}
\end{table*}

\paragraph{Human Baseline.} We recruited 375 human participants, ages 18--29, from Prolific to complete a matched version of the model experiments on a subset of the full dataset (n=132) used for model evaluation. Participants provided informed consent in accordance with the approved institutional review board protocol. They completed the same goal-directed tool-placement paradigm as models: on each trial, they viewed a physical scene, placed the tool, predicted the outcome of their action, observed the same 32-frame rollout feedback shown to models, and then either replanned on the same goal or, after completing the interaction phase, predicted outcomes for new counterfactual actions in the same scene (by clicking on the scene to indicate where each movable object would end, which we converted to image coordinates for comparison with simulator ground truth). Humans completed an approximately 15-minute study and were compensated at an average rate of \$10/hour, with additional performance-based bonuses awarded for successfully solving puzzles or making accurate predictions.

\paragraph{Measures.}
We measure binary action success and continuous prediction quality for chosen and novel actions. Let $u$ index an agent--task pair and $t$ an attempted tool placement.

\textbf{Action success.}
We use the simulator's recorded binary goal outcome:
\[
S_{u,t}
=
\mathbf{1}\{\text{goal achieved by action }a_{u,t}\},
\qquad
S_u^{\mathrm{ever}}
=
\max_{1\leq t\leq T_u}S_{u,t},
\]
where $T_u$ is the number of executed attempts. Figure~\ref{fig:interaction}A compares first-attempt success with success achieved within the attempt budget. The correspondence analyses use individual-attempt success for chosen-action prediction and first-attempt success for novel prediction after one rollout.

\textbf{Prediction quality.}
For each scored dynamic object $r$ correctly represented as remaining in the scene, we compare its predicted endpoint $\hat{\mathbf p}_r$ with its simulated endpoint $\mathbf p_r$:
\[
e_r=\left\lVert\hat{\mathbf p}_r-\mathbf p_r\right\rVert_2,
\qquad
q_r=\exp\!\left(-\frac{e_r^2}{2\sigma^2}\right),
\qquad
\mathrm{PQ}=\frac{1}{|\mathcal R|}\sum_{r\in\mathcal R}q_r.
\]
We use $\sigma=150$ pixels, one quarter of the scene width. The Gaussian score gives graded spatial credit while tolerating small localization errors: errors of 50 and 150 pixels receive scores of approximately 0.95 and 0.61. Correctly predicted exits receive one when the exit side also matches; state or side mismatches receive zero. PQ measures spatial similarity, not percentage accuracy or confidence.

\textbf{Chosen- and novel-action prediction.}
Chosen-action PQ, $P_{u,t}$, evaluates predictions made before observing the corresponding rollout. Novel-action PQ applies the same scoring rule to an untried placement. Terminal probes are evaluated before and after interaction using the same placement; a separate early probe is evaluated before and after the first rollout. Probe queries occur in isolated branches and do not supply information to action selection.

\textbf{Feedback benefit.}
Figure~\ref{fig:interaction}B reports paired differences between feedback and retry-only conditions:
\[
\delta_Y
=
\frac{1}{|\mathcal U_0|}
\sum_{u\in\mathcal U_0}
\left(Y_u^{\mathrm{feedback}}-Y_u^{\mathrm{retry}}\right),
\]
where $\mathcal U_0$ contains eligible agent--task pairs with the same failed first action in both conditions. The outcomes $Y$ are subsequent success, chosen-action PQ on the next attempt, and novel-action PQ after one rollout. These are between-condition differences.

\subsection{Interaction and Feedback-Control Design}
\label{sec:question-interaction}

Agents choose a placement, predict its outcome, and observe visual feedback and success/failure status. Each placement starts from the same initial scene; full-feedback episodes terminate upon success or after eight attempts. We compare first-attempt with episode-level success, initial with terminal chosen-action PQ, and pre-interaction with post-interaction novel-action PQ. 

Additional attempts and stopping upon success can produce apparent improvement without informative feedback. We therefore compare full feedback with a retry-only condition that receives neither rollout images nor outcome status. The image-based branches share their first action. In the archived runner, all branches stop on a shared first-attempt success; after a shared first failure, outcome-hidden branches continue to eight attempts without seeing status. Our matched comparison conditions on this failure,
so continuation reveals no later outcomes (Appendix~\ref{app:model_prompts}).

Among episodes sharing an unsuccessful first action, we compare subsequent solve rate, chosen-action PQ on the next attempt, and novel-probe PQ after one rollout. This design isolates the benefit of feedback beyond additional opportunities to act. Initial-to-terminal chosen-PQ changes are descriptive because the selected action can change; novel-probe comparisons hold the queried action fixed.

\subsection{Measuring Correspondence Across Abilities}
\label{sec:question-correspondence}

\paragraph{Action success and chosen-action prediction.}
We test whether successful actions have higher PQ than failed actions. For each agent, we fit
\[
P_{u,t}
=
\alpha_{g(u)}+\beta S_{u,t}+\gamma_t+\varepsilon_{u,t},
\]
with exact-task effects $\alpha_{g(u)}$, categorical attempt effects $\gamma_t$, and weights $1/T_u$ giving episodes equal total weight. The coefficient $\beta$ estimates the within-task success-associated PQ difference, identified by episodes containing both failed and successful attempts.

\paragraph{Chosen-action and novel-action prediction.}
We assess terminal chosen--novel PQ correspondence using partial Spearman correlations controlling for layout and tool direction. Sensitivity analyses additionally account for initial prediction scores, rollout exposure, and available action and scene characteristics to assess the contribution of shared difficulty.

\paragraph{Action success and novel-action prediction.}
Unsuccessful episodes can receive more feedback because successful episodes terminate early. We therefore compare novel-probe PQ after exactly one rollout, using first-action success as the predictor and adjusting for pre-interaction probe PQ, layout, and tool direction. This tests correspondence at a common feedback checkpoint. For measured model results, 95\% confidence intervals resample whole layouts, preserving paired directions and repeated observations. These analyses estimate conditional associations and not direct causal effects.
\section{Results}

\subsection{Does interaction improve model performance?}
\label{sec:interaction}

\begin{figure}[t]
\centering
\includegraphics[width=\linewidth]{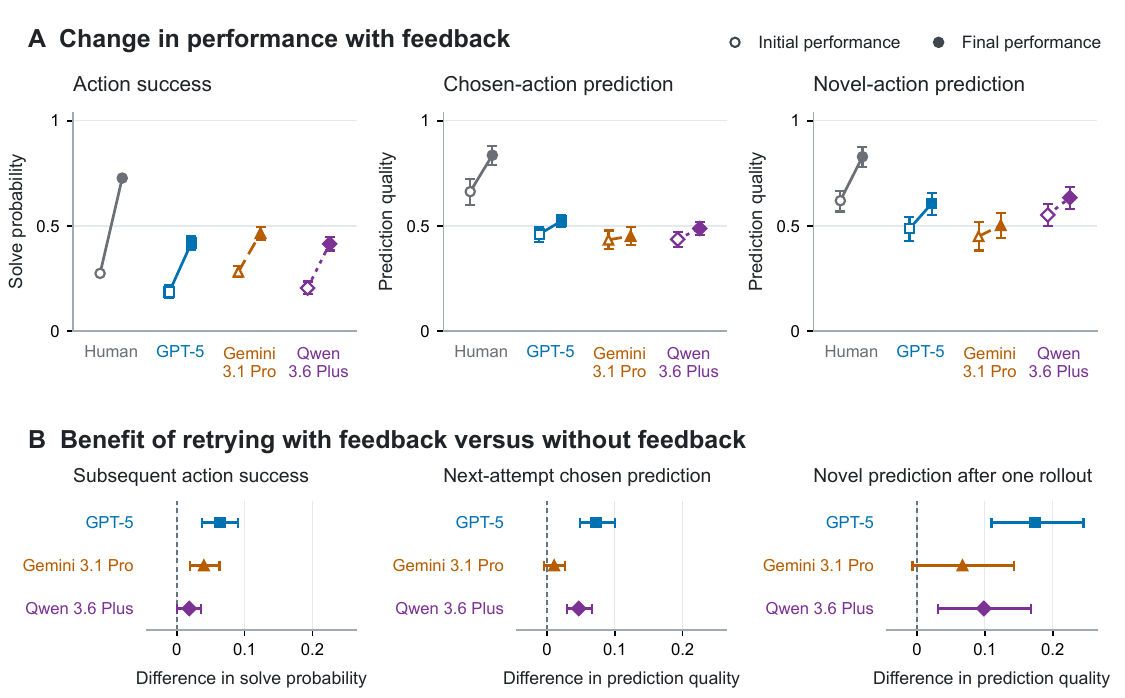}
\caption{\textbf{Models improve with interaction, but feedback
benefits vary across abilities.}
\textbf{(A)} Changes in action success and prediction quality
from initial to final performance. Novel-action predictions
are evaluated on the same untried placement before and after
interaction. Human performance is shown in gray.
\textbf{(B)} Benefits of feedback beyond additional attempts,
comparing performance with and without feedback after the
same failed first action. Novel-action prediction is measured
after one rollout. Whiskers indicate 95\% confidence intervals
where available.}
\label{fig:interaction}
\end{figure}

\paragraph{Repeated attempts improve observed performance.}
On the 1,651-task common, prediction-reconciled population,
first-attempt to by-budget solve rates increased from 18.8\%
to 41.8\% (GPT-5), 28.3\% to 46.5\% (Gemini 3.1 Pro), and
20.3\% to 41.6\% (Qwen 3.6 Plus; Figure~\ref{fig:interaction}A).
Chosen-action PQ rose modestly from 0.462 to 0.525 for GPT-5,
0.435 to 0.453 for Gemini, and 0.435 to 0.487 for Qwen.
On 116 matched novel-action probes, pre/post PQ increased
from 0.478 to 0.594, 0.452 to 0.497, and 0.546 to 0.618,
respectively. The separately reported human reference shows
larger initial-to-final changes on its own task sample. 

\paragraph{Models outperform random search.}
To assess whether goal completion could be explained by
uninformed action selection, we computed the expected
eight-attempt success rate under uniform sampling from
the valid-placement grids.
Across 1,651 generated goals with compatible simulator-derived
solution densities, expected random-search success was 16.6\%
(95\% CI [14.2, 19.1]), compared with 39.1\% for GPT-5,
43.5\% for Gemini, and 38.9\% for Qwen on the same tasks.
These matched comparisons establish better-than-uniform
action selection rather than a benefit from feedback.

\paragraph{Feedback improves performance beyond retrying.}
Repeated attempts give models more chances to succeed,
even without feedback. To test whether the information
provided by feedback yields an additional benefit,
we compare matched full-feedback and retry-only branches
after the \emph{same unsuccessful first placement}
(Figure~\ref{fig:interaction}B). 
Feedback raised subsequent solve probability by
6.0 percentage points for GPT-5 (95\% CI [3.2,8.7]),
4.0 for Gemini ([2.0,6.2]), and 2.1 for Qwen ([0.5,3.9]).
Next-attempt chosen-PQ benefits were 0.073 for GPT-5
and 0.045 for Qwen, while the interval around Gemini's
0.010 estimate included zero. At the equal one-rollout novel-action checkpoint, feedback improved prediction quality for GPT-5 (0.177)
and Qwen (0.099), but not reliably for Gemini (0.060,
95\% CI [-0.016, 0.139]).

Together, these comparisons distinguish effective action
selection from the benefits of interaction. Models outperform
uniform random placement, and feedback further improves
goal completion beyond retrying. Its predictive benefits,
however, vary across models and measures.

\subsection{Do action success and predictive competence correspond?}
\label{sec:correspondence}

We next ask whether a successful placement is accurately
predicted \emph{before} execution, and whether prediction
quality for chosen actions corresponds to prediction quality
for untried alternatives. These analyses concern relationships
among abilities, rather than changes in performance alone.

\begin{figure}[t]
\centering
\includegraphics[width=\linewidth]{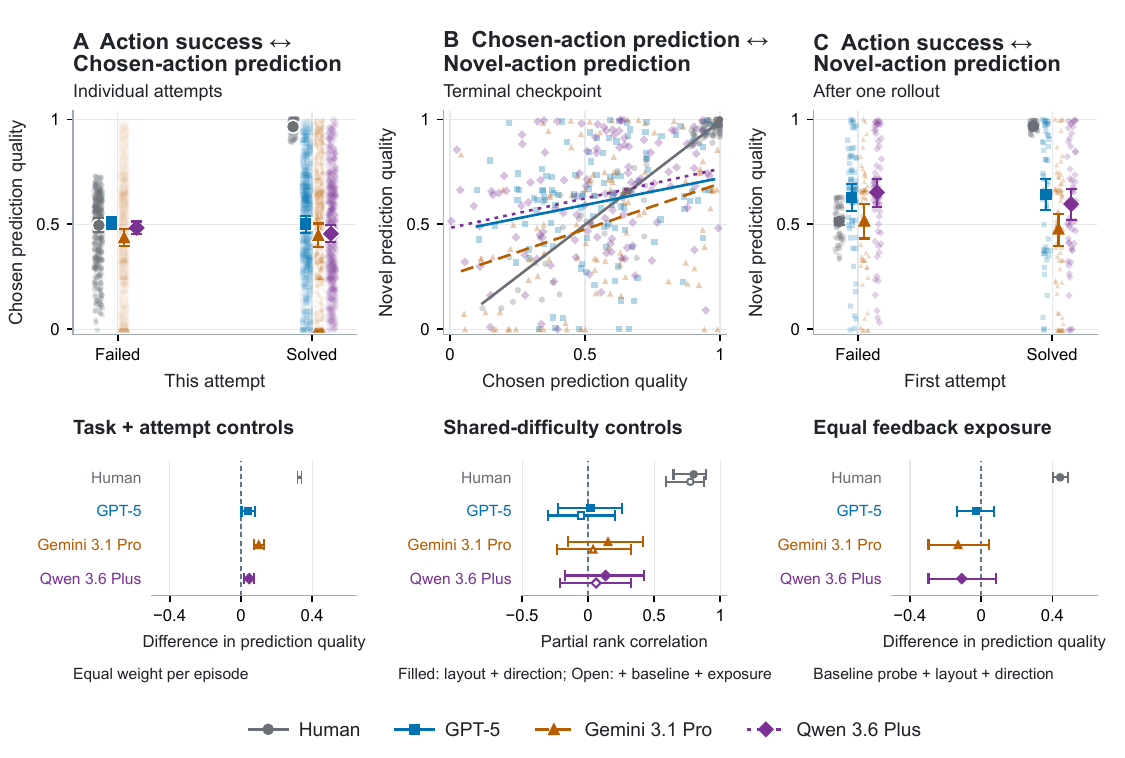}
\vspace{-1.2em}
\caption{\textbf{Acting successfully does not guarantee
accurate prediction.}
\textbf{(A)} Successful actions are associated with higher
chosen-action prediction quality.
\textbf{(B)} Prediction quality for chosen and novel actions
is positively correlated before adjustment, but the
relationship weakens after controlling for shared difficulty.
\textbf{(C)} Initial action success is not reliably associated
with better prediction of novel actions after one rollout.
Top panels show descriptive results; bottom panels show
adjusted associations. Human performance is shown in gray,
and whiskers indicate 95\% confidence intervals.}
\label{fig:correspondence}
\end{figure}

\paragraph{Successful actions are better predicted, but retain substantial error.}
Within exact goals, models forecast the physical consequences
of successful placements somewhat better than failed placements
(Figure~\ref{fig:correspondence}A). Controlling for goal and
attempt number, success-associated chosen-PQ differences were
0.044 for GPT-5 (95\% CI [0.008,0.082]),
0.106 for Gemini ([0.077,0.137]), and
0.044 for Qwen ([0.018,0.070]).
However, chosen-action PQ on successful attempts remained
approximately 0.45--0.50, and successful and unsuccessful
prediction distributions overlapped. Thus, successful placements
were better predicted on average, but successfully completing a task did not mean that models could accurately predict what would happen as a result of their actions.

\paragraph{Adjusted chosen--novel prediction correspondence remains uncertain.}
Chosen--novel PQ is descriptively correlated, but shared
scene difficulty can make both forecasts simultaneously
easy or hard. After controlling for layout and tool direction,
partial rank correlations were $-0.086$, $0.101$, and $0.134$
for GPT-5, Gemini, and Qwen. Adding baseline prediction scores
and rollout exposure yielded $-0.125$
(95\% CI [$-0.353$,0.107]), $-0.003$ ([$-0.282$,0.293]),
and $0.083$ ([$-0.183$,0.345]), respectively.
Each interval includes zero
(Figure~\ref{fig:correspondence}B).
These estimates leave the strength of cross-action
correspondence among models uncertain.

\paragraph{Early success and novel prediction at equal feedback exposure.}
Successful episodes can stop sooner than failed ones,
producing unequal terminal feedback histories. We therefore
examine prediction of a fixed untried placement after
exactly one rollout, adjusting for its pre-interaction PQ,
layout, and tool direction.
Adjusted early-success-associated differences were
$-0.034$ for GPT-5 (95\% CI [$-0.130$,0.067]),
$-0.116$ for Gemini ([$-0.275$,0.049]), and
$-0.109$ for Qwen ([$-0.309$,0.089];
Figure~\ref{fig:correspondence}C).
None resolves a positive or negative relationship at
this common feedback checkpoint.

\paragraph{Prediction quality compared with a simple baseline.}
We also compared the models' predictions with a simple
alternative: assuming that nothing moves. This baseline
predicts that each object stays at its starting position
and the tool stays where it was placed. We evaluated these
predictions using the same prediction quality (PQ) measure.
For \textit{successful chosen actions}, all three models outperformed
this baseline: GPT-5 achieved a PQ of 0.500 versus 0.312
for no-motion (difference: 0.188, 95\% CI [0.160, 0.214]),
Gemini 0.449 versus 0.328 (0.121 [0.075, 0.165]),
and Qwen 0.454 versus 0.316 (0.138 [0.118, 0.161]).
For \textit{novel actions predicted after interaction}, however,
the results were mixed. GPT-5 scored 0.594 versus 0.571
(0.023 [$-0.039$, 0.090]), Gemini 0.497 versus 0.562
($-0.065$ [$-0.154$, 0.021]), and Qwen 0.618 versus
0.547 (0.071 [0.016, 0.126]). Only Qwen's advantage
for novel actions had a confidence interval entirely
above zero. These comparisons show that the models'
predictions contain useful information beyond a simple
static guess, particularly for successful actions, but
this advantage does not consistently extend to novel
actions. Because the baseline uses exact starting
coordinates, it provides a task-specific reference,
not a general chance level.

\subsection{Feedback controls and specialist-model extension}
\label{sec:controls}

We use additional controls to examine the information
available during interaction and the demands of the
prediction interface, then extend the evaluation to
a robotics-specialist model.

\paragraph{What information helps models learn from feedback?}
Full feedback provides 32 visual rollout frames and an
explicit success/failure label. To separate their
contributions, we evaluated frames-only and status-only
conditions on 132 tasks. Full feedback did not
improve goal completion beyond status alone
(Appendix~\ref{app:feedback}), although this does not
rule out a role for visual trajectories in prediction.

We also tested whether providing observable object states directly, rather than requiring models to extract them from images, improves task performance. In this condition, observable-state JSON replaces both
the initial scene image and rollout frames with object
positions, geometry, and time-ordered states, without
revealing hidden physical parameters
(Appendix~\ref{app:symbolic_trace_feedback}).
Across 1,651 common tasks, JSON improved solve rates
relative to visual input for GPT-5 (47.1\% vs. 41.6\%)
and Gemini (49.0\% vs. 46.3\%), but reduced performance
for Qwen (28.1\% vs. 41.5\%).
These mixed results suggest that structured inputs
can help some models, but not consistently.
Because JSON changes both the initial scene representation
and subsequent feedback, this comparison cannot isolate
the effect of visual perception alone.

\paragraph{Perception and coordinate demands.}
To test basic scene perception, we asked multiple-choice
questions about object shapes, counts, movability, and
spatial relationships using the same initial scenes as
the main experiments.
Across 670 eligible questions per model, accuracy was
93.9\% for GPT-5 (629 correct), 96.1\% for Gemini (644),
and 94.0\% for Qwen (630); unanswered responses count
as incorrect. This control used a compatible JSON-object
output interface rather than identical historical
prompting settings.
A separate temporal VQA control found high recognition
of observed motion, while coordinate replays showed that
most outcomes were insensitive to small perturbations
(Appendix~\ref{app:perception}).
These results constrain basic recognition and coordinate
sensitivity as explanations for poor model prediction. 
At the same time, recognizing observed states is not equivalent to
forecasting unseen physical consequences.

\paragraph{Testing a robotics-specialist model.}
To examine whether the findings extend to a model specialized
for embodied reasoning, we evaluated Gemini Robotics-ER 2
on a subset of 132 tasks.
With visual feedback, it solved 100/132 tasks (75.8\%).
Successful actions were associated with more accurate
chosen-action predictions after controlling for goal
and attempt number (difference: 0.180, 95\% CI
[0.118, 0.237]).
The additional terminal novel-action PQ gain under
full feedback relative to retry-only was
0.052 (95\% CI [$-0.001$, 0.106]), leaving its
magnitude uncertain.
Unlike the one-rollout comparison in
Figure~\ref{fig:interaction}B, this estimate concerns
prediction at the terminal checkpoint.
This shows a positive success--prediction
association while leaving the additional feedback benefit
for novel-action prediction unresolved.
Because task coverage differs, its success rate should
not be directly compared with the full-bank averages
of the three general-purpose models
(Appendix~\ref{app:robotics}).
\section{Discussion}\label{sec:discussion}

A successful action tells us what an agent achieved, but not
necessarily what it understood about the consequences.
Inspired by Craik's account of internal models, we argue that
physical competence should be evaluated not only through
goal-directed action, but also through the ability to anticipate
the outcomes of chosen and untried actions. Our findings reveal
why this distinction matters. LMMs can solve physical goals
and benefit from feedback, yet successful actions are often
accompanied by inaccurate predictions. Success is modestly
associated with better prediction of the chosen action, but
this relationship leaves substantial predictive error.
Moreover, correspondence involving novel actions becomes
less reliable after accounting for shared task difficulty
and feedback exposure. The central finding is therefore not
that acting and predicting are entirely disconnected, but
that success alone provides incomplete evidence of broader
physical understanding.

\paragraph{What models gain from feedback.}
Models substantially outperform uniform random placement,
while the feedback-versus-retry comparison shows a
benefit from observed outcomes. These controls distinguish
effective action selection from improvement through feedback:
beating random search does not demonstrate learning,
and improvement over repeated attempts does not establish
a benefit from feedback. Because model weights remain fixed,
the measured feedback benefits reflect information used
within the interaction. However, benefits vary across models
and measures. Improved goal completion therefore does not,
by itself, establish reliable prediction of chosen or
untried actions.

\paragraph{Why does prediction matter when an action succeeds?}
Solving a goal need not require predicting every object's
endpoint. An agent may choose an effective action while
misjudging other consequences. Our evaluation therefore treats
goal achievement and prediction as complementary abilities,
rather than dismissing successful behavior. This distinction
matters when evaluating agents expected to consider alternatives,
satisfy new constraints, or avoid unintended effects.
Success on the current goal does not test these additional
demands. Prospective predictions provide a separate measure
of how well an agent anticipates what its actions will do.

\paragraph{Could poor prediction reflect the interface?}
Models may struggle to interpret visual scenes or produce
numerical coordinates rather than to reason about physics.
But we found static scene-recognition accuracy to be 93.9--96.1\%.
Temporal VQA, coordinate-robustness, and structured-state
controls further address interface concerns
(Appendix~\ref{app:perception}). However, recognizing visible
features or observed motion is not equivalent to forecasting
unseen outcomes. Structured-state input also changes both
the representation and the actions models select.
These controls constrain simple interface-based explanations,
but do not fully separate physical inference from perception
and response generation.

\paragraph{What generalizes beyond these tasks?}
The contribution is an evaluation principle, not
a claim that the same performance gaps hold in every setting.
Testing action success and prediction for the same interventions
reveals whether effective behavior is accompanied by accurate
forecasts. This does not require perfect correlations among
abilities: actions differ in predictability, and our adjusted
estimates leave cross-action correspondence uncertain.
The argument rests not on weak correlations alone,
but also on the prediction errors accompanying successful
actions. Together, these measurements show why goal completion
should not substitute for direct evaluation of predictive
competence.

\paragraph{Limitations \& Future Work.}
We study a limited set of LMMs in deterministic 2D
environments, and our novel-action probes test generalization
within scenes rather than across environments or goals.
Our probes measure prediction, not whether better forecasts
actually improve later decisions. A useful next test would
change the goal after an agent succeeds, examining whether
accurate predictions of alternative actions support adaptation
when a previously successful action is no longer sufficient.
Related work could test whether explicitly training models
to predict consequences improves this ability. Another open
question is whether agents can recognize when their own
predictions are unreliable. Finally, richer environments
and additional model families would help establish how
broadly these findings generalize.

\paragraph{Broader Impacts.}
Joint evaluation can expose prediction failures hidden by
goal-success metrics and help prevent overconfidence in
systems intended to act in physical settings. Conversely,
success on this controlled benchmark should not be treated
as evidence of real-world reliability.

\paragraph{Conclusion.}
We introduce a joint evaluation of planning, prediction,
and transfer in interactive physical tasks. Models show
meaningful action competence and benefit from feedback,
but successful behavior does not ensure accurate forecasts
of its consequences. Evaluations should measure what agents
achieve alongside what they can predict about chosen and
untried actions. 
\clearpage
\begin{ack}
This project was supported by Google--BAIR Commons.
EY was supported by the Boston Cambridge Alignment Initiative AI Safety Research Fellowship, the CIFAR Next Generation Trainee Fellowship for the Learning in Machines \& Brains program, and ONR MURI. We thank members of the Gopnik Lab, the BAIR community and the CBAI community for helpful discussions.
\end{ack}

\bibliography{refs}
\bibliographystyle{plainnat}

\clearpage

\appendix

\section{Appendix}
\setcounter{figure}{0}
\setcounter{table}{0}
\renewcommand{\thefigure}{A\arabic{figure}}
\renewcommand{\thetable}{A\arabic{table}}

\setlength{\floatsep}{9pt plus 2pt minus 2pt}
\setlength{\textfloatsep}{11pt plus 2pt minus 3pt}
\setlength{\intextsep}{9pt plus 2pt minus 2pt}
\setlength{\abovecaptionskip}{5pt}
\setlength{\belowcaptionskip}{0pt}

\newsavebox{\appendixtablebox}
\newcommand{\appfittable}[1]{%
  \sbox{\appendixtablebox}{#1}%
  \ifdim\wd\appendixtablebox>\linewidth
    \resizebox{\linewidth}{!}{\usebox{\appendixtablebox}}%
  \else
    \usebox{\appendixtablebox}%
  \fi
}

\tcbset{
  appendixprompt/.style={
    colback=gray!3,
    colframe=gray!35,
    boxrule=0.45pt,
    arc=1.5pt,
    left=5pt, right=5pt,
    top=5pt, bottom=5pt,
    before skip=5pt, after skip=8pt,
    breakable
  }
}

\subsection{Model prompting protocol}
\label{app:model_prompts}

The action-centered protocol asks for a proposed placement \emph{and} prospective predictions of the resulting object endpoints in the same JSON response, before the simulator executes that placement. The model does not decide when to stop. Success-visible branches stop after solving a goal. In the original-model runner, all visual branches also stop on a shared first-attempt success; after a shared initial failure, the hidden-status branches continue to the fixed budget without outcome labels. The matched feedback effect is estimated only among those shared first failures. The prompt explicitly specifies scene mobility, tool geometry and acceleration, a $600\times600$ bottom-left-origin coordinate system, and validity constraints. All models are queried without weight updates.

\subsubsection*{Exact system-prompt variant}
The full prompt begins with the following system instructions; the compact variant replaces only the first sentence with ``You solve a visual tool-placement task.'' The rest of the task rules, schema, and feedback protocol are unchanged.
\begin{tcolorbox}[appendixprompt]
\footnotesize\ttfamily
You are an expert physical reasoning agent solving deterministic 2D rigid-body physics puzzles.\par
Use the static scene image and any rollout evidence supplied on the current turn.\par
The experimenter controls continuation; being asked for another candidate does not by itself imply success or failure.\par
Do not decide when the experiment should stop.\par
Return only the exact JSON schema requested in each prompt.
\end{tcolorbox}

\subsubsection*{Action and prospective-prediction request}
On each attempt, the rendered user request identifies the goal, attempt budget, initial scene, movable objects, tool dynamics, and objects to forecast. Its combined response schema is exemplified by:
\begin{tcolorbox}[appendixprompt]
\small
\begin{verbatim}
Goal: {goal_text}
You may be asked for up to {attempt_budget} valid candidate placements.
The experimenter controls continuation; a new turn does not reveal the outcome.

The environment uses a 600 x 600 coordinate space.
- The origin (0,0) is at the bottom-left corner.
- Black objects are fixed; listed colored objects are movable.
- Choose where the whole orange ball tool fits without overlap.
- {tool_dynamics and goal-specific scene rules}

Return one JSON object containing the selected placement and
prospective terminal-state predictions for each queried object:
{"action":"drop","point":[x,y],"coordinate_predictions":[...],
 "reasoning":"<brief reasoning>"}
\end{verbatim}
\end{tcolorbox}
This is an abbreviated schema illustration, \emph{not} a verbatim rendered prompt. For each listed object, the JSON forecast supplies an \texttt{id} and \texttt{state}. An in-scene object has a center \texttt{point}; an exiting object has an \texttt{exit\_side} and null point. Orientation can also be given for noncircular objects but is not used in the primary endpoint PQ. Each placement is simulated afresh from the same initial scene. The prompt specifies the 72-pixel-diameter orange tool, upward/downward acceleration and placement constraints. The exact templates, rendered prompts, and logged responses are available in the repository's \texttt{prompts/README.md} and experiment runners.

\subsubsection*{Feedback and context retention}
The four image-initialized arms share the same initial action and prospective prediction. Full feedback supplies the latest 32 rollout frames and explicit success/failure status; frames-only omits status; status-only omits frames; retry-only supplies neither. Structured-state JSON replaces the initial visual scene and the 32-frame rollout with observable state records; because this changes the initial input, its first action is generated independently. For later requests, the initial scene, prior actions and prospective predictions, and any status labels revealed in that branch remain in textual context. Earlier rollout media are removed; only the latest rollout is supplied. Fixed novel-action probes occur in isolated branches that do not inform the solver.

\subsubsection*{Worked two-attempt cycle}
In a documented GPT-5 run, the goal was to bring a blue plank into contact with the orange tool while leaving it partly inside the green container. The model proposed $[250,520]$ and prospectively predicted object endpoints; the placement failed (chosen-action PQ $=0.774$). After seeing the rollout and failure status, it placed the tool at $[160,520]$ and succeeded, although its new prospective prediction quality fell to $0.665$. Thus, a better action did not imply a more accurate forecast of the action's consequences. The full rendered user messages, model predictions, observed coordinates, and outcome records appear at \url{https://github.com/vp-2026/virtual_physics/blob/main/docs/worked_interaction_example.md}.

\subsection{Sampling temperature sensitivity}
\label{app:temperature_sensitivity}

To assess whether model performance depended strongly on sampling temperature, we ran goal-stratified temperature checks for Gemini and Qwen 3.6 Plus. We compared deterministic sampling to two higher-temperature settings: temperature = 0.2 on a 156-goal stratified sample, and temperature = 1.0 on a separate 156-goal stratified sample. Across these checks, aggregate solve rates changed little with temperature (Table~\ref{tab:temperature_sensitivity}). Temperature = 0.2 produced a small apparent increase over temperature = 0, whereas temperature = 1.0 was essentially indistinguishable from temperature = 0. Most individual goals also retained the same solved/failed status across temperatures, suggesting that the main results are not driven by a narrow choice of sampling temperature.

\begin{table}[!htbp]
\centering
\small
\setlength{\tabcolsep}{4pt}
\renewcommand{\arraystretch}{1.08}
\appfittable{%
\begin{tabular}{llrrr}
\toprule
Contrast & Model & Temp.\ 0 solve rate & Comparison solve rate & Difference \\
\midrule
0 vs.\ 0.2 & Gemini & 30.8\% & 33.3\% & +2.5 pp \\
0 vs.\ 0.2 & Qwen 3.6 Plus & 24.4\% & 27.6\% & +3.2 pp \\
0 vs.\ 1.0 & Gemini & 46.0\% & 45.3\% & $-0.7$ pp \\
0 vs.\ 1.0 & Qwen 3.6 Plus & 42.7\% & 43.3\% & +0.6 pp \\
\bottomrule
\end{tabular}%
}
\vspace{1em}
\caption{\textbf{Sampling temperature has little effect on goal-stratified model performance.}
Solve rates are shown for paired temperature contrasts within goal-stratified samples. Differences are in percentage points relative to temperature~0.}
\label{tab:temperature_sensitivity}
\end{table}

\subsection{Human experiment interface}
\label{app:human_interface}

\begin{figure}[!htbp]
\centering
\includegraphics[width=\linewidth]{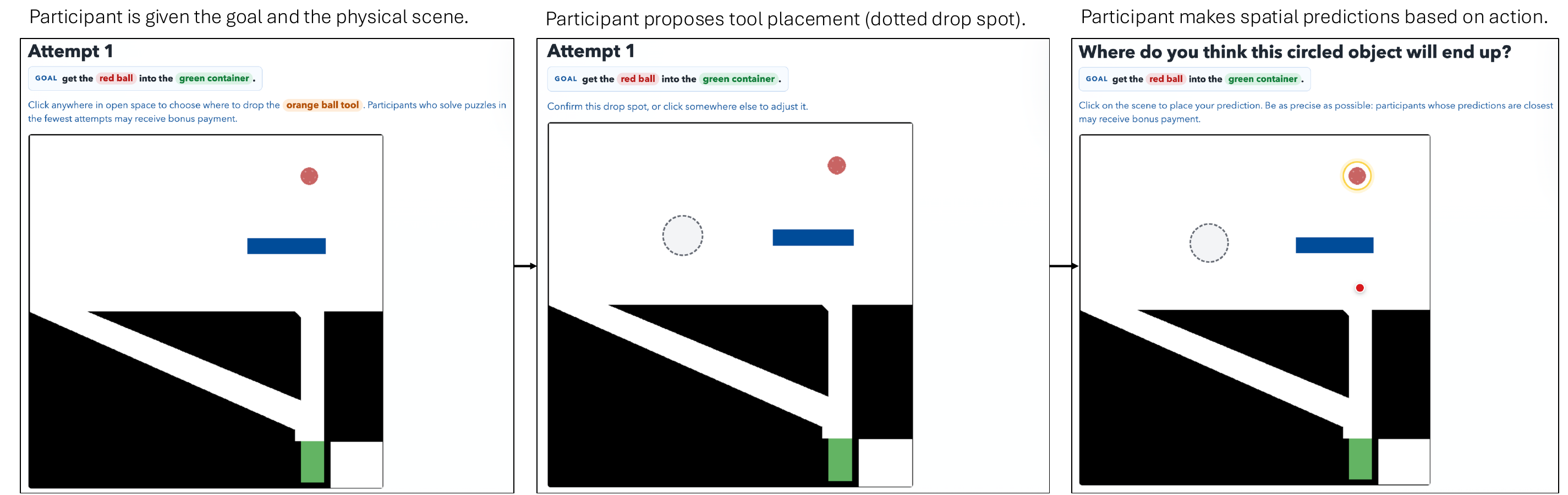}
\caption{\textbf{Human experiment interface.}
Participants viewed the goal and physical scene, proposed a tool placement by clicking in the scene, and then made spatial predictions about where queried (circled) objects would end up before observing the rollout.}
\label{fig:human_interface}
\end{figure}

Human participants completed a matched interactive version of the virtual tool-use task. On each attempt, participants first saw the goal and the physical scene, then clicked in the scene to propose where to drop the orange ball tool. The selected placement was shown back to the participant as a dotted drop spot, allowing them to confirm the placement or adjust it before submission. Before observing the resulting rollout, participants made spatial endpoint predictions by clicking where they thought each queried object would end up. Thus, the human interface matched the model protocol at the action level: each attempt required both an action proposal and a prospective prediction about the consequences of that same action. After the rollout, participants could use the visual outcome feedback to revise their next placement until the puzzle was solved or the attempt budget was exhausted. Figure~\ref{fig:human_interface} shows the three main stages of a human trial: viewing the goal and scene, proposing a tool placement, and predicting object endpoints.

\subsection{Human reference aggregates and availability}
\label{app:human_aggregates}
The human study uses a separate set of 375 logged sessions. The human aggregate reference curves retained in Figures~\ref{fig:interaction} and~\ref{fig:correspondence} come from the separate participant experiment; the finalized public model-only reanalysis does not rerun the private human data. In Figure~\ref{fig:interaction}A the human first/final success rates are 0.275/0.728, chosen PQ is 0.663/0.837 and novel PQ is 0.621/0.830. For Figure~\ref{fig:correspondence}, author-supplied adjusted human associations are 0.329 (success/chosen PQ), 0.800 and 0.775 (chosen/novel partial ranks with increasing controls), and 0.444 (first-success/early-novel PQ). The participant-level observations are not part of the public model release. These references have a different task population and are not treated as matched estimates of human--model treatment differences. Consent restrictions preclude releasing participant-level observations.

\subsection{Goal categories and validity of the final scene assets}
\label{app:goal_category_performance}
The 1,651 generated goals cover the five physical categories in Table~\ref{tab:goals}; the 132 canonical goals are a separate containment panel. The benchmark excludes overly easy generated goals based on the simulator-derived density of valid successful placements, but uses the same maximum of eight valid attempts for every goal. Three layouts had historically inconsistent initial screenshots and world states. We regenerated those scenes from the executed simulator worlds, reran their 183 affected action units and required probes, and kept their prior observations in the archival release. All 66 final layouts now match their native simulator renderings. The updated figures and tables throughout this paper use the reconciled corrected observations; all other task records were left unchanged. Two unavailable provider-error probes are excluded only from the matched 116-task transfer population, not scored as prediction failures.

\begin{figure}[!htbp]
\centering
\includegraphics[width=.88\linewidth]{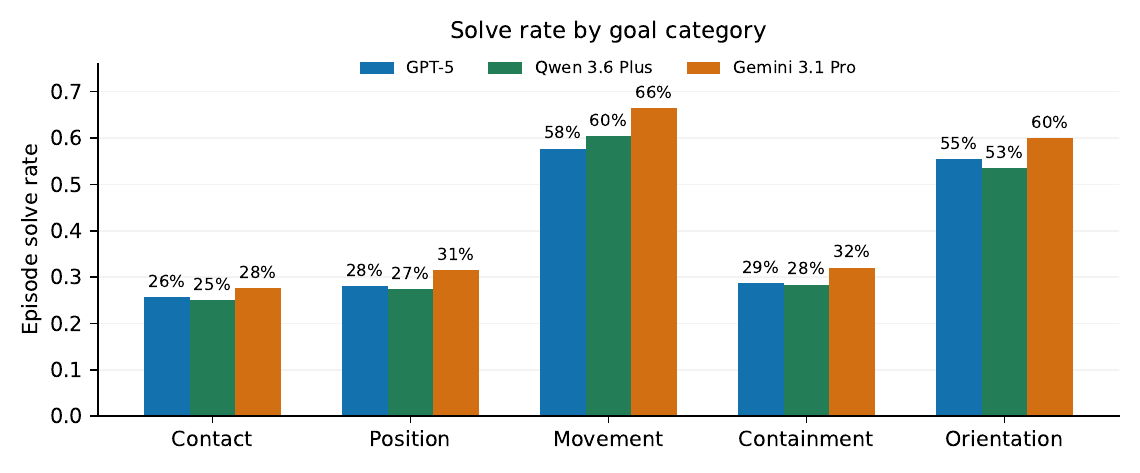}
\caption{\textbf{Final solve rate by generated goal category.} Each model is evaluated on the same 1,651 category-specific tasks.}
\label{fig:goal_category_performance}
\end{figure}

\subsection{Symbolic trace feedback control}
\label{app:symbolic_trace_feedback}

To test whether weak prediction reflected difficulty extracting state from image rollouts, we ran a symbolic-feedback control in which models received JSON descriptions instead of screenshots and image-frame feedback. The JSON specified the coordinate system and observable object geometry, position, color, and movability, but did not provide hidden simulator parameters such as mass, density, friction, elasticity, or causal/function labels. Thus, this condition provided a structured encoding of the same visible state information, rather than privileged access to the simulator. We report additional feedback-control results in Section~\ref{app:feedback}.

For the initial scene, models received an observable-state JSON representation. The following abbreviated layout illustrates the format:

\begin{tcolorbox}[appendixprompt]
\scriptsize
\begin{verbatim}
{
  "coordinate_space": {
    "width": 600,
    "height": 600,
    "origin": "bottom-left",
    "units": "pixels"
  },
  "objects": {
    "static1": {
      "type": "Container",
      "innerColor": "green",
      "width": 5,
      "movable": false
    },
    "static2": {
      "type": "Poly",
      "color": "black",
      "vertices": [[220,350],[220,400],[300,380],[300,350]],
      "movable": false
    },
    "object1": {
      "type": "Ball",
      "color": "red",
      "position": [240,415],
      "radius": 15,
      "movable": true
    }
  }
}
\end{verbatim}
\end{tcolorbox}

Rollout feedback likewise contained 32 ordered observable states rather than image frames; the following is an abbreviated example:

\begin{tcolorbox}[appendixprompt]
\scriptsize
\begin{verbatim}
{
  "rollout_duration_seconds": 10.0,
  "moving_objects": {
    "object1": {
      "color": "red",
      "type": "Ball",
      "geometry": {"position": [240, 415], "radius": 15},
      "timesteps": "32 states; first [240.0,414.98], last [478.216,15.997]"
    },
    "tool": {
      "color": "orange",
      "type": "Ball",
      "geometry": {"radius": 36},
      "timesteps": "32 states; first [155.0,440.02], last [377.928,563.142]"
    }
  }
}
\end{verbatim}
\end{tcolorbox}

\subsection{Feedback decomposition, retry, and structured-state controls}
\label{app:feedback}
The broad episode-success table below uses the 1,651 common completed tasks. Full feedback combines 32 visual rollout frames and explicit outcome status, whereas retry-only omits both. JSON replaces initial visual scenes and rollouts with observable state descriptions and has a separately generated first action. None of these differences identifies an isolated causal effect of visual perception.

\begin{table}[!htbp]
\centering\small
\setlength{\tabcolsep}{5pt}
\appfittable{%
\begin{tabular}{lrrrr}
\toprule
Model & Visual & Retry & JSON & Visual$-$retry (pp) [95\% CI] \\
\midrule
GPT-5 & 41.61 & 36.83 & 47.12 & 4.78 [2.67,6.90] \\
Gemini 3.1 Pro & 46.34 & 43.49 & 49.00 & 2.85 [1.40,4.46] \\
Qwen 3.6 Plus & 41.49 & 39.73 & 28.10 & 1.76 [0.41,3.12] \\
\bottomrule
\end{tabular}%
}
\vspace{1em}
\caption{\textbf{Broad feedback-control episode solve rates} ($n=1{,}651$ common tasks). All success rates are percentages; the last column gives a paired probability difference in percentage points with 95\% layout-bootstrap intervals.}
\label{tab:broad_feedback}
\end{table}

\noindent\textbf{Conditioning on the same failed first attempt.} Figure~\ref{fig:interaction}B uses shared unsuccessful initial actions, rather than all episodes, to avoid confounding repeated opportunities with feedback. The separate sample sizes for this test are $n=1{,}332/1{,}177/1{,}308$ (GPT-5/Gemini/Qwen). Early novel-action benefit is evaluated after one rollout on $n=60/52/63$ eligible initial failures. The numerical results are shown in Table~\ref{tab:paired_feedback}. Qwen's later-success confidence interval now excludes zero, unlike the pre-correction interval.

\begin{table}[!htbp]
\centering\small\setlength{\tabcolsep}{4pt}
\appfittable{%
\begin{tabular}{lrrr}
\toprule
Model & Subsequent success (pp) & Next chosen PQ & Early novel PQ \\
\midrule
GPT-5 & 6.01 [3.24,8.69] & 0.073 [0.049,0.100] & 0.177 [0.114,0.251] \\
Gemini 3.1 Pro & 3.99 [2.03,6.20] & 0.010 [$-0.006$,0.026] & 0.060 [$-0.016$,0.139] \\
Qwen 3.6 Plus & 2.14 [0.45,3.86] & 0.045 [0.028,0.064] & 0.099 [0.032,0.168] \\
\bottomrule
\end{tabular}%
}
\vspace{1em}
\caption{\textbf{Full feedback minus retry after the same unsuccessful initial action.} Success differences are percentage points; prediction differences are PQ units. Whiskers/intervals reflect whole-layout resampling, not independent model seeds.}
\label{tab:paired_feedback}
\end{table}

\noindent\textbf{Feedback components on the canonical tasks.} Full, status-only, frames-only, retry and JSON arms are available for the 132 canonical tasks for each model. Full-versus-status-only success differences do not clearly exclude zero. Status-only and frames-only therefore identify a narrower question about goal completion, not whether observed trajectories matter for prediction of alternatives.

\begin{table}[!htbp]
\centering\small\setlength{\tabcolsep}{5pt}
\appfittable{%
\begin{tabular}{lrrrrr}
\toprule
Model & Full & Status & Frames & Retry & JSON \\
\midrule
GPT-5 & 72.73 & 74.24 & 71.21 & 68.94 & 78.03 \\
Gemini 3.1 Pro & 81.06 & 78.79 & 77.27 & 76.52 & 80.30 \\
Qwen 3.6 Plus & 72.73 & 71.97 & 73.48 & 69.70 & 55.30 \\
\bottomrule
\end{tabular}%
}
\vspace{1em}
\caption{\textbf{Canonical feedback-component episode solve rates} (\% of $n=132$ tasks per agent/arm). JSON provides observable states rather than visual frames. All-task episode rates must not be confused with the initial-failure conditional effects in Figure~\ref{fig:interaction}B.}
\label{tab:canonical_feedback}
\end{table}

\subsection{Shared task difficulty and estimator sensitivity}
\label{app:difficulty}
For the success--chosen prediction association we fit
\[
P_{u,t}=\alpha_{g(u)}+\beta S_{u,t}+\gamma_t+\varepsilon_{u,t},
\]
using exact-goal effects, categorical attempt effects and inverse episode-length weights. A whole-layout bootstrap preserves repeated attempts and both tool directions. The coefficient is a conditional PQ difference associated with success, not the causal effect of making an action successful.

\begin{table}[!htbp]
\centering\small
\appfittable{%
\begin{tabular}{lrr}
\toprule
Model & Attempt observations & Success-associated PQ [95\% CI] \\
\midrule
GPT-5 & 9,350 & 0.044 [0.008,0.082] \\
Gemini 3.1 Pro & 8,623 & 0.106 [0.077,0.137] \\
Qwen 3.6 Plus & 9,281 & 0.044 [0.018,0.070] \\
\bottomrule
\end{tabular}%
}
\vspace{1em}
\caption{\textbf{Exact-task and attempt-adjusted action-success/chosen-PQ associations.} Main 1,651-task population; 95\% whole-layout bootstrap intervals (2,000 draws). Models use different numbers of observed attempts because successful episodes stop.}
\label{tab:action_pq_adjusted}
\end{table}

\noindent\textbf{Prediction across chosen and novel actions.} The terminal partial Spearman analysis holds the 116 matched tasks fixed across models. The simpler specification partials out layout and tool direction; the richer specification also controls initial chosen PQ, baseline novel PQ, and rollout count. Rank transforms and nuisance fits are recomputed within each bootstrap sample. The positive unadjusted relationships need not represent a model-specific capability to predict arbitrary other actions once shared task difficulty is considered.

\begin{table}[!htbp]
\centering\small\setlength{\tabcolsep}{4pt}
\appfittable{%
\begin{tabular}{lrrr}
\toprule
Model & Layout+direction partial $\rho$ & Richer partial $\rho$ & Early success--novel PQ \\
\midrule
GPT-5 & $-0.086$ [$-0.336$,0.144] & $-0.125$ [$-0.353$,0.107] & $-0.034$ [$-0.130$,0.067] \\
Gemini 3.1 Pro & 0.101 [$-0.195$,0.372] & $-0.003$ [$-0.282$,0.293] & $-0.116$ [$-0.275$,0.049] \\
Qwen 3.6 Plus & 0.134 [$-0.176$,0.427] & 0.083 [$-0.183$,0.345] & $-0.109$ [$-0.309$,0.089] \\
\bottomrule
\end{tabular}%
}
\vspace{1em}
\caption{\textbf{Chosen--novel partial correlations and first-success/early-novel associations} ($n=116$ matched tasks, 65 layouts). The final column adjusts baseline novel PQ, layout and direction at the common one-rollout checkpoint and reports PQ differences, not correlations. All intervals are 95\% layout-bootstrap intervals.}
\label{tab:chosen_novel_partial}
\end{table}

\noindent\textbf{PQ-scale sensitivity.} Re-scoring under Gaussian scales $\sigma\in\{75,100,150\}$ pixels shows that qualitative patterns often persist, but statistical thresholds are not invariant. We therefore interpret the primary $\sigma=150$ results as graded spatial similarity under a stated tolerance, not percentage accuracy or a universal measure of world-model competence. Instructions for reproducing the reported estimates from the released model records are provided in the repository's \texttt{scripts/README.md}.

\subsection{Perception and coordinate robustness controls}
\label{app:perception}

\noindent\textbf{Static scene recognition.}
We tested whether models could recognize basic visual
properties of the 66 physics environment
screenshots from the main evaluation.
Each scene had 11 multiple-choice questions covering
object shapes, counts, movability, spatial relationships,
coarse locations, and containment. Movability information
was provided in the instructions, so models were not
required to infer hidden physical properties from
appearance alone. Of 726 questions, we excluded 56
quadrant-location questions where an object's center
was within 60 pixels of a quadrant boundary. This avoids
penalizing small localization differences near an
arbitrary boundary, leaving 670 eligible questions
per model.

Models received scene images and returned their answers
as JSON objects, using compatible low-reasoning-effort
settings and a 16,384-token cap. JSON was the response
format, not an additional source of scene information.
Missing or invalid answers were counted as incorrect.

\begin{table}[!htbp]
\centering\small\setlength{\tabcolsep}{4pt}
\appfittable{%
\begin{tabular}{lrrrr}
\toprule
Model & Correct & Eligible & Accuracy (\%) & 95\% CI (\%) \\
\midrule
GPT-5 & 629 & 670 & 93.88 & [91.84, 95.79] \\
Gemini 3.1 Pro & 644 & 670 & 96.12 & [94.49, 97.60] \\
Qwen 3.6 Plus & 630 & 670 & 94.03 & [89.37, 97.47] \\
\bottomrule
\end{tabular}%
}
\vspace{1em}
\caption{\textbf{Static visual question accuracy on the
final corrected scenes.} Confidence intervals use 10,000
bootstrap resamples of the 66 layouts, keeping questions
from the same layout together. They reflect variation
across layouts, not repeated model runs.}
\label{tab:current_vqa}
\end{table}

\noindent\textbf{Additional perception tests.}
A separate historical static-JSON test provided
structured descriptions of scenes instead of images.
Accuracy was 97.8\% for GPT-5, 98.7\% for Gemini,
and 83.5\% for Qwen (565/677 correct for Qwen).
We also evaluated recognition of observed motion
using a historical battery of 204 questions about
32-frame rollouts. These included 132 questions about
tool movement direction, 32 about the red ball's final
horizontal position relative to its start, and 40 about
whether the red ball moved. Accuracy was 94.6\%,
98.5\%, and 98.0\%, respectively.

These tests suggest that models generally recognize
the tested features of visible scenes and observed
motion. However, they do not assess every aspect of
physical perception, such as complex collisions.
More importantly, identifying what has already happened
is different from predicting what will happen after
an untried action.

\noindent\textbf{Coordinate robustness.}
We examined whether small changes in tool placement
substantially altered task outcomes. Using an earlier
fixed-sequence replay archive, we rounded recorded
placements to the nearest 10-pixel grid point and
replayed the original action sequences. Episode outcomes
remained unchanged in 95.4--99.6\% of cases across
model--condition groups.

We also tested eight predetermined neighboring
placements, shifting each tool position by five pixels
horizontally, vertically, or along both axes. These
shifts preserved the original action outcome in
87.0--90.7\% of comparisons. Invalid placements
counted as failures, and we did not select the
best-performing neighbor. Both percentages measure
agreement with the original outcome, not success rates.
These analyses used earlier recorded actions without
allowing models to adapt to changed outcomes. The
neighboring-placement test covered first attempts and
originally successful actions, rather than every action
in the final evaluation.

\noindent\textbf{Prediction-scoring sensitivity.}
We examined whether the findings depended on how
strictly prediction errors were penalized. We rescored
the same forecasts using spatial scales of
$\sigma=75,100,150$ pixels. For example, a 100-pixel
endpoint error receives scores of approximately
0.41, 0.61, and 0.80, respectively. Smaller scales
therefore require more precise predictions.

Across these settings, the tested relationships
between action success and chosen-action prediction,
as well as the PQ-based benefits of feedback, retained
their direction. Whether their 95\% confidence intervals
included zero also remained unchanged, although the
estimated magnitudes varied. Thus, the tested patterns
were not specific to the original scoring tolerance.

\noindent\textbf{Prompt sensitivity.}
Finally, we examined whether explicitly describing
the tasks as deterministic 2D physics problems affected
performance relative to shorter visual-task instructions.
Historical comparisons for GPT-5 and Gemini also differed
in attempt budgets, preventing us from isolating the
effect of wording.

For Qwen, a matched historical comparison used one
attempt on each of 132 tasks. The difference in PQ
between physics-explicit and shorter instructions
was $-0.007$ (95\% CI [$-0.042$, $0.028$]), with
no clear advantage for either version. However,
this comparison used an earlier three-second goal
criterion rather than the final two-second,
eight-attempt protocol. It therefore does not
establish that the final interactive results are
insensitive to instruction wording.

\subsection{Gemini Robotics-ER 2 specialist extension}
\label{app:robotics}
To examine whether our findings extend to models
specialized for embodied reasoning, we evaluated
\texttt{gemini-robotics-er-2-preview} on a subset of
environment--tool tasks in the dataset (n=132), separately from the three main LMMs. It solved 100/132 tasks (75.76\%) with
visual feedback, compared with 95/132 under retry-only
and 103/132 under observable-state JSON. After controlling
for goal and attempt number, successful actions were
associated with higher chosen-action PQ (difference:
0.180 [0.118, 0.237]; 455 attempted placements).
Across 127 eligible fixed novel-action probes, mean PQ
increased from 0.549 to 0.582, a gain of 0.033
[$-0.025$, 0.090]. The full-feedback minus retry-only
difference was 0.052 [$-0.001$, 0.106].
Because this extension covers only the canonical subset,
its success rate is not directly comparable to the main
models' 1,651-task averages.

\noindent\textit{Sample sizes and missingness.} The frozen release contains 1,692 generated diverse-goal tasks (about 300 in each of five categories). The common-completion population across the three LMMs evaluated has 1,651 tasks. Both Gemini and Qwen failed to complete all episodes and underwent additional recovery attempts before collection was closed. For Gemini, we increased the placement-repair ceiling (24 → 48 → 96); for Qwen, we reran incomplete episodes fresh and increased output-token allowances (8,192 → 16,384 → 32,768 tokens) following empty, length-truncated responses. These efforts recovered 113 Qwen episodes, but 40 Qwen episodes remained incomplete. The eight-valid-action budget was unchanged throughout. Incomplete episodes are not scored as failures, and we ran up to three retries on models that did not complete the episode before opting to exclude from the analyses.

\noindent\textbf{Code and data availability.} Task manifests, scene assets, simulator code, exact prompts, evaluation scripts, and finalized model outputs are available at \url{https://github.com/vp-2026/virtual_physics}. Instructions for offline reproduction of the reported model analyses are provided in the repository's \texttt{scripts/README.md}. Only aggregate human statistics are reported; individual participant-level records are not publicly released because consent did not authorize that distribution.

\newpage
\section*{NeurIPS Paper Checklist}

\begin{enumerate}

\item {\bf Claims}
    \item[] Question: Do the main claims made in the abstract and introduction accurately reflect the paper's contributions and scope?
    \item[] Answer: \answerYes{}.
    \item[] Justification: The abstract and introduction state the paper's main contribution: a joint evaluation of planning/replanning, prediction, and transfer in interactive visual physics. The claims are scoped to the evaluated LMMs, controlled 2D physics environments, and human reference condition, and the results are summarized consistently with the empirical findings in Section~4.

\item {\bf Limitations}
    \item[] Question: Does the paper discuss the limitations of the work performed by the authors?
    \item[] Answer: \answerYes{}.
    \item[] Justification: The paper discusses limitations in Section~5, including the use of a small set of LMMs, controlled 2D virtual physics scenes, endpoint-based behavioral measures, and limited access to the internal mechanisms of closed-source models. It also notes that future work should extend the protocol to broader model families, richer embodied environments, and training or feedback regimes that encourage acting, forecasting, and generalizing to cohere.

\item {\bf Theory assumptions and proofs}
    \item[] Question: For each theoretical result, does the paper provide the full set of assumptions and a complete (and correct) proof?
    \item[] Answer: \answerNA{} 
    \item[] Justification: The paper is empirical and does not present formal theoretical results, theorems, or proofs. The mathematical definitions in the Experiments section specify evaluation metrics, not theoretical claims that require proof.

    \item {\bf Experimental result reproducibility}
    \item[] Question: Does the paper fully disclose all the information needed to reproduce the main experimental results of the paper to the extent that it affects the main claims and/or conclusions of the paper (regardless of whether the code and data are provided or not)?
    \item[] Answer: \answerYes{}.
    \item[] Justification: Sections~3 and Appendix~A document tasks, model protocols and settings, seed, frame sampling, human baseline, metrics, estimators, and selection rules. The public repository (\url{https://github.com/vp-2026/virtual_physics}) provides configurations, prompts, simulator and model archives, scripts, and missingness records. Offline reproduction instructions are provided in \texttt{scripts/README.md}. Individual human responses are withheld under consent terms, so aggregate human analyses cannot be fully rerun.

\item {\bf Open access to data and code}
    \item[] Question: Does the paper provide open access to the data and code, with sufficient instructions to faithfully reproduce the main experimental results, as described in supplemental material?
    \item[] Answer: \answerYes{}.
    \item[] Justification: Our repository (\url{https://github.com/vp-2026/virtual_physics}) releases task manifests, simulator code, prompts, VQA controls, finalized model outputs, and analysis scripts. The repository's \texttt{scripts/README.md} documents the environment and commands for reproducing the reported model analyses without additional model API calls. 

\item {\bf Experimental setting/details}
    \item[] Question: Does the paper specify all the training and test details (e.g., data splits, hyperparameters, how they were chosen, type of optimizer) necessary to understand the results?
    \item[] Answer: \answerYes{}.
    \item[] Justification: Section~3 specifies the virtual physics environment, goal bank, model inputs, rollout feedback format, model settings, experiment seed, human baseline, and evaluation metrics. Because we evaluate pretrained models rather than train new models, there are no optimizer or training-split details for the main LMM experiments.

\item {\bf Experiment statistical significance}
    \item[] Question: Does the paper report error bars suitably and correctly defined or other appropriate information about the statistical significance of the experiments?
    \item[] Answer: \answerYes{}.
    \item[] Justification: The main figures report error bars for the quantities supporting the central claims, and the captions specify whether they show confidence intervals or standard errors. The paper reports variability for task success, prediction quality, prediction updating, and predictive transfer.

\item {\bf Experiments compute resources}
    \item[] Question: For each experiment, does the paper provide sufficient information on the computer resources (type of compute workers, memory, time of execution) needed to reproduce the experiments?
    \item[] Answer: \answerYes{}.
    \item[] Justification: Model inference used hosted APIs, with provider compute details unavailable. Reproducing the released results took approximately two CPU-only minutes on an Apple M5 Pro with 64 GB memory, excluding API data collection and task generation.
    \begin{itemize}
        \item The answer \answerNA{} means that the paper does not include experiments.
        \item The paper should indicate the type of compute workers CPU or GPU, internal cluster, or cloud provider, including relevant memory and storage.
        \item The paper should provide the amount of compute required for each of the individual experimental runs as well as estimate the total compute. 
        \item The paper should disclose whether the full research project required more compute than the experiments reported in the paper (e.g., preliminary or failed experiments that didn't make it into the paper). 
    \end{itemize}
    
\item {\bf Code of ethics}
    \item[] Question: Does the research conducted in the paper conform, in every respect, with the NeurIPS Code of Ethics \url{https://neurips.cc/public/EthicsGuidelines}?
    \item[] Answer: \answerYes{}.
    \item[] Justification: The research conforms to the NeurIPS Code of Ethics. Human participants provided informed consent under an approved institutional review board protocol and were compensated for participation. 

\item {\bf Broader impacts}
    \item[] Question: Does the paper discuss both potential positive societal impacts and negative societal impacts of the work performed?
    \item[] Answer: \answerYes{}.
    \item[] Justification: The paper discusses broader impacts in the Discussion section. The positive impact is a more diagnostic evaluation of physical reasoning and world-model claims in multimodal systems; the main risk is that apparent task success may lead users to overestimate the reliability of LMMs in physical or embodied settings, which our evaluation is designed to expose rather than amplify.
    
\item {\bf Safeguards}
    \item[] Question: Does the paper describe safeguards that have been put in place for responsible release of data or models that have a high risk for misuse (e.g., pre-trained language models, image generators, or scraped datasets)?
    \item[] Answer: \answerNA{}.
    \item[] Justification: The paper does not release a pretrained model, image generator, scraped dataset, or other asset with high misuse risk. Released assets consist of synthetic 2D physics task specifications, prompts, simulator/evaluation code, and model outputs.

\item {\bf Licenses for existing assets}
    \item[] Question: Are the creators or original owners of assets (e.g., code, data, models), used in the paper, properly credited and are the license and terms of use explicitly mentioned and properly respected?
    \item[] Answer: \answerNo{}.
    \item[] Justification: The paper credits the original Virtual Tools paradigm~\citep{allen2020rapid} and describes the evaluated API models. The public repository releases the project code and bundled simulator under the MIT license and documents upstream attribution, permission scope, and third-party licensing in \texttt{docs/licensing.md}. Asset-specific permissions for upstream task layouts and derived images remain undocumented; the simulator-code license does not establish permission to relicense these assets or other third-party materials.

\item {\bf New assets}
    \item[] Question: Are new assets introduced in the paper well documented and is the documentation provided alongside the assets?
    \item[] Answer: \answerYes{}.
    \item[] Justification: The paper introduces task specifications, prompts, model outputs, simulator code for regenerating rollouts, and evaluation scripts. These assets are documented in the public repository, including generation procedures, evaluation metrics, and relevant software dependencies.

\item {\bf Crowdsourcing and research with human subjects}
    \item[] Question: For crowdsourcing experiments and research with human subjects, does the paper include the full text of instructions given to participants and screenshots, if applicable, as well as details about compensation (if any)? 
    \item[] Answer: \answerYes{}.
    \item[] Justification: Section~3 describes the human baseline, including recruitment from Prolific, participant age range, task structure, approximate study duration, and compensation rate. Screenshots of the study interface are provided in Appendix~A; individual participant responses are not publicly released. 

\item {\bf Institutional review board (IRB) approvals or equivalent for research with human subjects}
    \item[] Question: Does the paper describe potential risks incurred by study participants, whether such risks were disclosed to the subjects, and whether Institutional Review Board (IRB) approvals (or an equivalent approval/review based on the requirements of your country or institution) were obtained?
    \item[] Answer: \answerYes{}.
    \item[] Justification: The human study was conducted under an approved institutional review board protocol (approved in the US under an R1 institution). Participants provided informed consent before participating. The study involved minimal-risk behavioral interaction with synthetic virtual physics scenes, and data analyses are de-identified.

\item {\bf Declaration of LLM usage}
    \item[] Question: Does the paper describe the usage of LLMs if it is an important, original, or non-standard component of the core methods in this research? Note that if the LLM is used only for writing, editing, or formatting purposes and does \emph{not} impact the core methodology, scientific rigor, or originality of the research, declaration is not required.
    \item[] Answer: \answerYes{}.
    \item[] Justification: LMMs are the primary objects of evaluation in this paper, and Section~3 describes how they are queried, including inputs, prompts, output format, frame feedback, decoding settings, and experiment seed. Any use of LLMs for writing or editing assistance did not determine the scientific claims or evaluation results.

\end{enumerate}

\end{document}